\RequirePackage{latexml}
\iflatexml
\documentclass[10pt]{article}
\usepackage{amsmath,amssymb,graphicx,booktabs,colortbl,xcolor,hyperref}
\else
\documentclass[10pt,logo,copyright]{giga-report}
\fi
\usepackage[authoryear,sort&compress,round]{natbib}

\usepackage{iftex}
\ifPDFTeX
    \usepackage[utf8]{inputenc}
    \usepackage[T1]{fontenc}
\fi

\usepackage{parskip}
\usepackage{microtype}
\usepackage{multirow}
\usepackage{subcaption}
\usepackage{tabularx}
\usepackage{makecell}
\usepackage{setspace}
\usepackage{float}
\usepackage{xurl}
\usepackage{placeins}
\usepackage{afterpage}

\title{SpeedWAM: Motion-Aware Adaptive Speed Control for Robot Manipulation}
\iflatexml
\usepackage{authblk}
\date{}
\author[1,2]{Zihan Guan}
\author[2,3]{Chaojun Ni}
\author[2,4]{Zhekai Wang}
\author[2,5]{Xinyu Zhou}
\author[6]{Xiaofeng Wang}
\author[1]{Zhenliang He}
\author[4]{Shiji Zhou}
\author[2]{Zheng Zhu\textsuperscript{\textdagger}}
\author[1]{Shiguang Shan\textsuperscript{\textdagger}}
\affil[1]{Institute of Computing Technology, Chinese Academy of Sciences}
\affil[2]{GigaAI}
\affil[3]{Peking University}
\affil[4]{Beihang University}
\affil[5]{Soochow University}
\affil[6]{Tsinghua University}
\else
\makeatletter
\gdef\@author{%
{\Authfont
Zihan Guan\textsuperscript{1,2}\quad
Chaojun Ni\textsuperscript{2,3}\quad
Zhekai Wang\textsuperscript{2,4}\quad
Xinyu Zhou\textsuperscript{2,5}\quad
Xiaofeng Wang\textsuperscript{6}\\[3pt]
Zhenliang He\textsuperscript{1}\quad
Shiji Zhou\textsuperscript{4}\quad
Zheng Zhu\textsuperscript{2,\textdagger}\quad
Shiguang Shan\textsuperscript{1,\textdagger}}\\[7pt]
{\Affilfont
\textsuperscript{1}Institute of Computing Technology, Chinese Academy of Sciences\quad
\textsuperscript{2}GigaAI\\[2pt]
\textsuperscript{3}Peking University\quad
\textsuperscript{4}Beihang University\quad
\textsuperscript{5}Soochow University\quad
\textsuperscript{6}Tsinghua University}\\[6pt]
{\Authfont Project Page: \href{https://speedwam.github.io/}{https://speedwam.github.io/}}
}
\makeatother
\fi
\iflatexml\else
\correspondingauthor{}
\fancypagestyle{speedwamfirst}[firststyle]{%
  \fancyfoot[L]{\footerfont \textsuperscript{\textdagger} Corresponding authors.\\
    \copyrightext}%
}
\fi
\renewcommand{\today}{2026-12-01}
\hypersetup{
    pdftitle={SpeedWAM: Motion-Aware Adaptive Speed Control for Robot Manipulation},
    pdfauthor={Zihan Guan, Chaojun Ni, Zhekai Wang, Xinyu Zhou, Xiaofeng Wang, Zhenliang He, Shiji Zhou, Zheng Zhu, Shiguang Shan},
    pdfsubject={Motion-aware adaptive speed control for robot manipulation},
    pdfkeywords={SpeedWAM, world-action models, robot manipulation, adaptive speed control}
}

\iflatexml
\newcommand{\abscontent}{}
\else
\definecolor{AbstractBackground}{HTML}{F7F9FC}
\renewcommand{\abscontent}{%
  \begin{mdframed}[backgroundcolor=AbstractBackground,linecolor=AbstractBackground,
    linewidth=0pt,topline=false,bottomline=false,rightline=false,leftline=false,
    innerleftmargin=10pt,innerrightmargin=10pt,
    innertopmargin=9pt,innerbottommargin=9pt,
    skipabove=0pt,skipbelow=0pt,nobreak=true]
    {\large\bfseries\headingfont Abstract}\par\vspace{0.5em}%
    \noindent\parbox{\linewidth}{\absfont\theabstract}%
  \end{mdframed}%
}

\fi

\iflatexml
\renewcommand{\afterpage}[1]{#1}
\def\Needspace#1{}
\fi

\begin{document}
\maketitle
\iflatexml
\begin{center}
\textsuperscript{\textdagger} Corresponding authors.\\
Project Page: \href{https://speedwam.github.io/}{https://speedwam.github.io/}
\end{center}
\fi
\iflatexml\else
\thispagestyle{speedwamfirst}
\enlargethispage{-\baselineskip}
\vspace{-22pt}
\fi
\begin{abstract}

World--action models (WAMs) jointly learn robot actions
and visual dynamics for manipulation.
When trained through imitation, these models can learn
to complete tasks successfully but still inherit the
slow pace of demonstrations, prolonging task-completion
time.
Humans adapt their pace to the current task state,
combining rapid movements with slower, precise adjustments
to complete tasks quickly and successfully.
Inspired by this ability, we aim to enable robots to
adjust their execution speed during a task.
We present SpeedWAM, a framework for reducing
task-completion time while maintaining high success
rates through motion-aware adaptive speed control.
We jointly train a speed-conditioned world--action
model on action and video targets sampled from the
same demonstrations at different time intervals.
During execution, we first generate action chunks
under different speed conditions, then compare their
proposed motions using task context, including current
robot state and execution history, to select one
for execution.
On RoboTwin, SpeedWAM achieves an average $1.77\times$
speedup in total task-completion time compared with
unaccelerated execution of the same model.
Compared with using the highest speed condition throughout the task, adaptive control improves success rate by 6.38 percentage points.
On real robots, adaptive control achieves an average
$1.67\times$ speedup over unaccelerated execution
and improves average success rate by 21.67 percentage
points compared with using the highest speed condition
throughout the task.

\end{abstract}
\abscontent

\afterpage{\begin{figure}[!t]
    \centering
    \includegraphics[width=\linewidth]{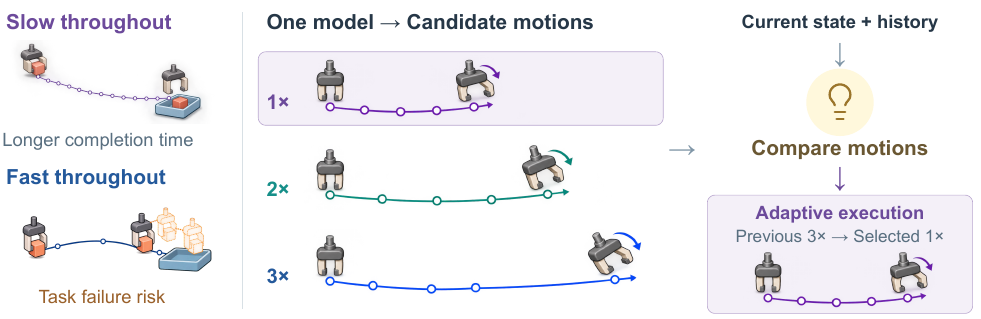}
    \caption{\textbf{Motion-aware adaptive speed control.}
    Slow execution prolongs task completion, while fast
    execution can compromise success.
    SpeedWAM generates motions at different speeds with
    one model. The selector compares these motions using
    task state and execution history, then selects one
    to execute.}
    \vspace{-12pt}
    \label{fig:intro}
\end{figure}
}
\section{Introduction}
\label{sec:introduction}

Humans adjust their pace during manipulation to complete
tasks both quickly and successfully~\citep{qiu2025humanpolicy,hoque2026egodex,nvidia2025groot,li2025mimicdreamer,fitts1954information,marteniuk1987constraints}. For example, they may move an object quickly toward
a target, then slow down to align and place it accurately.
Robot models~\citep{black2025pi05,team2025gigabrain,team2026gigabrain,yuan2026fastwam,bi2026motus,wang2026nativemem,ni2026swiftvla,zhao2023act,chi2023diffusionpolicy} trained through imitation, however, can
learn to complete a task successfully but still inherit
the slow pace of demonstrations.
The robot may therefore need many small movements
to complete the task, prolonging task-completion
time~\citep{demospeedup}.
Increasing execution speed throughout the task
can compromise success during alignment or
placement~\citep{demospeedup,tempovla}.
This motivates models that can adjust execution speed
to the current task state.

World--action models (WAMs)
~\citep{yuan2026fastwam,bi2026motus,ye2026halo,li2026wam,team2025gigaworld,team2026gigaworldb,ni2025recondreamer,shen2025videovla,tian2024seer}
learn robot actions together with their visual consequences,
using future observations as additional supervision
for action learning.
GigaWorld-Policy~\citep{ye2026gigaworld} and
Fast-WAM~\citep{yuan2026fastwam} retain this supervision
during training but omit future-video generation at
deployment to reduce the time needed to generate actions.
Faster action generation, however, does not directly
change the execution pace learned from demonstrations.
A model can therefore generate actions quickly while
the robot still takes a long time to complete the task.
We investigate how WAMs can adjust execution speed
to balance completion time and task success.

Choosing an appropriate speed requires identifying
when faster motions can shorten task-completion
time and when slower motions are needed for success.
Given the same observation, actions generated under
different speed conditions can differ in displacement,
rotation, and the timing of gripper opening or closing.
Prior work reports that large per-step motion demands
at high execution speeds can exceed the controller's
tracking capability and increase tracking errors
~\citep{tempovla}.
Choosing a higher speed therefore requires assessing
whether its proposed motion can still successfully advance the
task.
This assessment depends on how the proposed movements
and gripper operations relate to the current task state
~\citep{huang2023voxposer,huang2024rekep,zhao2026verispace}.
Recent execution history provides feedback on earlier
actions~\citep{li2025have,liang2026robometer}, helping
the selector decide whether to maintain or adjust
the speed.
We therefore evaluate the motions proposed at different
speeds in the current task context before selecting
a speed.

We present SpeedWAM, a framework for reducing
task-completion time while maintaining high success
rates through motion-aware adaptive speed control.
To enable a single model to execute tasks at different
speeds, we train it on action and video targets sampled
from the same demonstrations at different time intervals.
Video prediction provides auxiliary supervision for action
learning during training and is omitted at deployment.
We provide the corresponding speed condition as input.
For higher speed conditions, we sample action targets
farther apart in time, so each action chunk covers
more of the demonstrated motion with the same number
of targets.
During execution, the model generates actions under
different speed conditions from the same observation
in a single batch.
An online selector compares their proposed motions
using the current task state and execution history,
then selects one to execute.

Experiments show that SpeedWAM completes tasks quickly
and successfully through adaptive speed control.
Our contributions are:
\begin{itemize}

    \item We develop a speed-conditioned world--action model
    trained jointly on action and video targets sampled
    from the same demonstrations at different time intervals.
    
    \item We introduce motion-aware adaptive speed control
    for fast and successful task completion.
    It selects execution speeds by comparing candidate
    motions generated under different speed conditions.
    
    \item On RoboTwin, adaptive speed control achieves an
    average $1.77\times$ speedup in total task-completion
    time compared with unaccelerated execution of the
    same model.
    It improves success rate by 6.38 percentage points
    compared with using the highest speed condition
    throughout the task.
    On real robots, it achieves an average $1.67\times$
    speedup over unaccelerated execution and improves
    average success rate by 21.67 percentage points
    compared with using the highest speed condition
    throughout the task.
    
\end{itemize}
\section{Related Work}
\label{sec:related_work}

\subsection{World--Action Models}
World--action models combine action learning with
visual-dynamics modeling for robot control.
GR-1~\citep{wu2023gr1}, GR-2~\citep{cheang2024gr2},
VideoVLA~\citep{shen2025videovla}, and Motus~\citep{bi2026motus}
combine video pretraining with joint prediction
of robot actions and future observations.
LingBot-VA~\citep{li2026lingbotva} and
DreamZero~\citep{ye2026dreamzero} combine autoregressive
video prediction with action generation, using
observation history to guide closed-loop manipulation.
VPP~\citep{hu2025vpp} generates actions
conditioned on predictive visual representations
from a video diffusion model.
VPP2~\citep{guo2026vpp2} uses a distilled single-step
visual planner to provide predictive representations
for action generation.
OpenWAM~\citep{wang2026openwam} examines
how video priors and information flow between video
and action modeling affect policy learning.

To reduce action-generation overhead,
GigaWorld-Policy~\citep{ye2026gigaworld} and
Fast-WAM~\citep{yuan2026fastwam} retain video supervision
during training but allow action generation without
future-video generation at deployment.
Such action-only inference speeds up action generation
but does not directly change the execution pace
learned from demonstrations.
SpeedWAM complements these advances by learning
to generate actions at different execution speeds
and comparing their proposed motions to adjust
the robot's pace during a task.

\subsection{Accelerating Robot Policy Execution}
Prior work improves robot execution efficiency by
reducing action-generation time and execution pauses,
or by learning to execute tasks faster than demonstrated.
Consistency Policy~\citep{prasad2024consistencypolicy}
and OneDP~\citep{wang2025onedp} use distillation to
reduce the denoising steps needed for action generation.
OpenVLA-OFT~\citep{kim2025openvlaoft} improves inference
efficiency through parallel decoding and action chunking.
RTC~\citep{black2025rtc} generates the next action chunk
while executing the current one, reducing pauses
between chunks. 
Other methods adjust the speed of demonstrations
before training so that models learn to execute
tasks faster:
DemoSpeedup~\citep{demospeedup} uses entropy-guided
subsampling, while EgoSpeedUp~\citep{oh2026egospeedup}
adjusts the timing of robot demonstrations using
human manipulation as a temporal reference. 
ESPADA~\citep{kim2026espada} uses task semantics and
gripper--object spatial relations to identify
demonstration segments for selective downsampling.
Reinforcement learning also provides a way to optimize
execution speed: SpeedAug~\citep{speedaug} fine-tunes
policies initialized from speed-augmented demonstrations,
while SpeedTuning~\citep{speedtuning} learns speed
decisions for a base policy.
TempoVLA~\citep{tempovla} learns a speed-conditioned
VLA policy from retimed demonstrations and selects
a speed before action generation.
SpeedWAM learns to generate actions at different
speeds through joint action and video supervision.
During execution, it generates action chunks under
different speed conditions from the same observation.
An online selector compares their proposed motions
using the current task state and execution history
to select one for execution.

\section{Method}
\label{sec:method}

SpeedWAM uses motion-aware adaptive speed control
to reduce task-completion time while maintaining
high success rates.
To support adaptive speed control, we train a
speed-conditioned world--action model on action and
video demonstrations at different speeds
(Sec.~\ref{sec:speed-policy}).
During execution, the model generates action chunks
under different speed conditions from the same
observation in a single inference batch.
We build a motion-aware online selector using
TypeSafe's JEV model~\citep{typesafe2026}.
The selector uses the current task state and execution
history to assess whether proposed motions help
complete the task quickly and successfully,
then selects one chunk to execute
(Sec.~\ref{sec:execution}).

\Needspace{3\baselineskip}
Specifically, at decision step $t$, the world--action model generates
an action chunk conditioned on multi-view RGB observations
$o_t$, robot state $p_t$, a language instruction $\ell$,
and a speed condition $s$ from the available set $\mathcal S$:
\begin{equation}
\widehat A_t^{(s)}
\sim \pi_\theta(\,\cdot\mid o_t,p_t,\ell,s),
\label{eq:policy}
\end{equation}
where $\pi_\theta$ denotes the action-generation
distribution parameterized by $\theta$.
Each chunk contains $H$ action targets, each specifying
the desired end-effector pose and gripper configuration
for each arm.
The model parameters $\theta$ and chunk length $H$
are shared across all speed conditions.

\subsection{Speed-Conditioned World--Action Model}
\label{sec:speed-policy}

\noindent\textbf{Multi-Speed Supervision.}
To train the model to execute at different speeds,
we use the speed condition to set the sampling interval
between action targets.
Each chunk has the same number of targets, so larger
sampling intervals make it span more of the demonstration.
This teaches the model to advance through the
demonstrated motion using fewer action targets.
We sample video targets over the same demonstration
interval to keep action and video supervision
temporally aligned (Fig.~\ref{fig:training}(a)).

\begingroup
\setlength{\intextsep}{12pt plus 2pt minus 2pt}
\begin{figure}[!htb]
    \centering
    \includegraphics[
        width=\textwidth
    ]{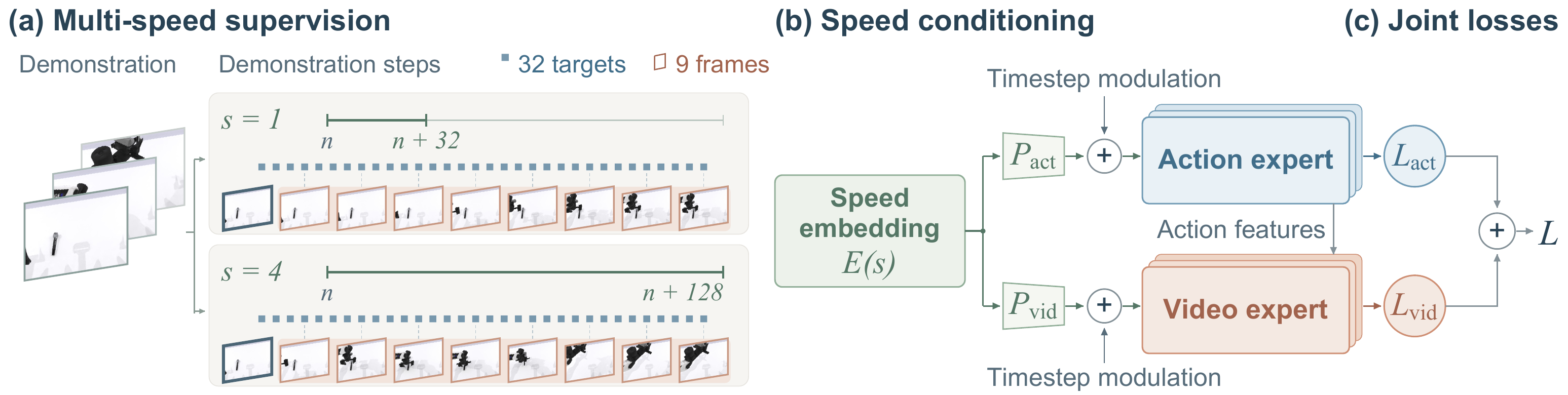}
    \caption{\textbf{Speed-conditioned action--video learning.}
    (a) Action and video targets span aligned intervals
    with a common endpoint.
    (b) A shared speed embedding conditions both experts
    through separate projections.
    (c)~Both experts train jointly with flow-matching losses.}
    \label{fig:training}
\end{figure}

\endgroup

Let $\{(I_m,a_m)\}_{m=0}^{L-1}$ denote a demonstration
of length $L$, where $I_m$ contains the multi-view RGB
observations and $a_m$ specifies the end-effector poses
and gripper configurations at step $m$.
At start index $n$, we uniformly sample an integer
speed condition $s\in\mathcal S$.
If $n+Hs<L$, we form an action chunk
of $H=32$ targets and a nine-frame video sequence:
\begin{align}
A_n^{(s)}
&=
\bigl(a_{n+ks}\bigr)_{k=1}^{H},
\label{eq:action-targets}\\
V_n^{(s)}
&=
\bigl(I_{n+4js}\bigr)_{j=0}^{8}.
\label{eq:video-targets}
\end{align}

The first frame $I_n$ is the current observation;
the other eight provide future-video supervision.
Both sequences end at demonstration step $n+Hs$.
Increasing $s$ extends this interval while keeping
both sequence lengths fixed.
We also train on incomplete windows near demonstration ends.
Here, $s$ is the sampling interval in demonstration steps.
At deployment, we generate action chunks conditioned on $s$
rather than replay a fixed sequence at another speed.
For a full training window, $Hs$ measures the span
in demonstration steps; actual chunk execution time
depends on the generated targets and execution interface.
Actual speedup measures the reduction in task-completion time.

For each arm, an action target specifies an absolute
end-effector position, an orientation encoded using
a continuous six-dimensional representation
~\citep{zhou2019rotation}, and a gripper opening.

\Needspace{5\baselineskip}
\noindent\textbf{Architecture and Speed Conditioning.}
The model's action and video experts are connected
through asymmetric attention~\citep{ye2026gigaworld}.
Action tokens attend to representations of the current
observation, robot state, and instruction, but not to
future-video tokens.
Future-video tokens also attend to action features,
so video prediction can use the proposed actions.

To condition both action and video generation on speed,
we encode $s$ using a learnable embedding $E(s)$ shared
by both experts.

Each expert applies its own linear projection to
$\operatorname{SiLU}(E(s))$ and adds the result to
its timestep modulation.
For expert $b\in\{\mathrm{act},\mathrm{vid}\}$,
the resulting modulation is
\begin{equation}
m_b(\tau_b,s)
=
m_b^{\mathrm{base}}(\tau_b)
+
P_b\!\left(\operatorname{SiLU}(E(s))\right),
\label{eq:speed-modulation}
\end{equation}
where $\tau_b$ is the flow-matching timestep for
expert $b$, $m_b^{\mathrm{base}}$ is its timestep
modulation before adding the speed condition,
and $P_b$ is its linear projection.
The resulting modulation is supplied to all
Transformer blocks in the corresponding expert
(Fig.~\ref{fig:training}(b)).
We zero-initialize both projections' weights and
biases, so the added term starts at zero.

\noindent\textbf{Training and Inference.}
We jointly train the action and video experts using
flow-matching losses~\citep{lipman2023flow}
(Fig.~\ref{fig:training}(c)):
\begin{equation}
\mathcal L
=
\mathcal L_{\mathrm{act}}
+
\lambda_v\mathcal L_{\mathrm{vid}},
\qquad \lambda_v=1.
\label{eq:loss}
\end{equation}

Action targets $A_n^{(s)}$ and future-frame latents from
$V_n^{(s)}$ supervise the action and video experts through
$\mathcal L_{\mathrm{act}}$ and $\mathcal L_{\mathrm{vid}}$, respectively.
Video-loss gradients also flow through the action features
and shared speed embedding, helping the model learn
actions at different speeds.
We update both experts and speed-conditioning parameters,
while keeping the video autoencoder and text encoder frozen.

At deployment, asymmetric attention enables speed-conditioned
action generation without future video.

\subsection{Motion-Aware Adaptive Speed Control}
\label{sec:execution}

At each decision step, the model generates action
chunks under different speed conditions.
Our selector uses the current task state and execution
history to evaluate their proposed motions and select
one chunk for execution, thereby adjusting execution
speed as the task progresses
(Fig.~\ref{fig:method}).

\afterpage{\begin{figure}[!t]
    \centering
    \includegraphics[width=\textwidth,trim={0bp 5bp 0bp 5bp},clip]{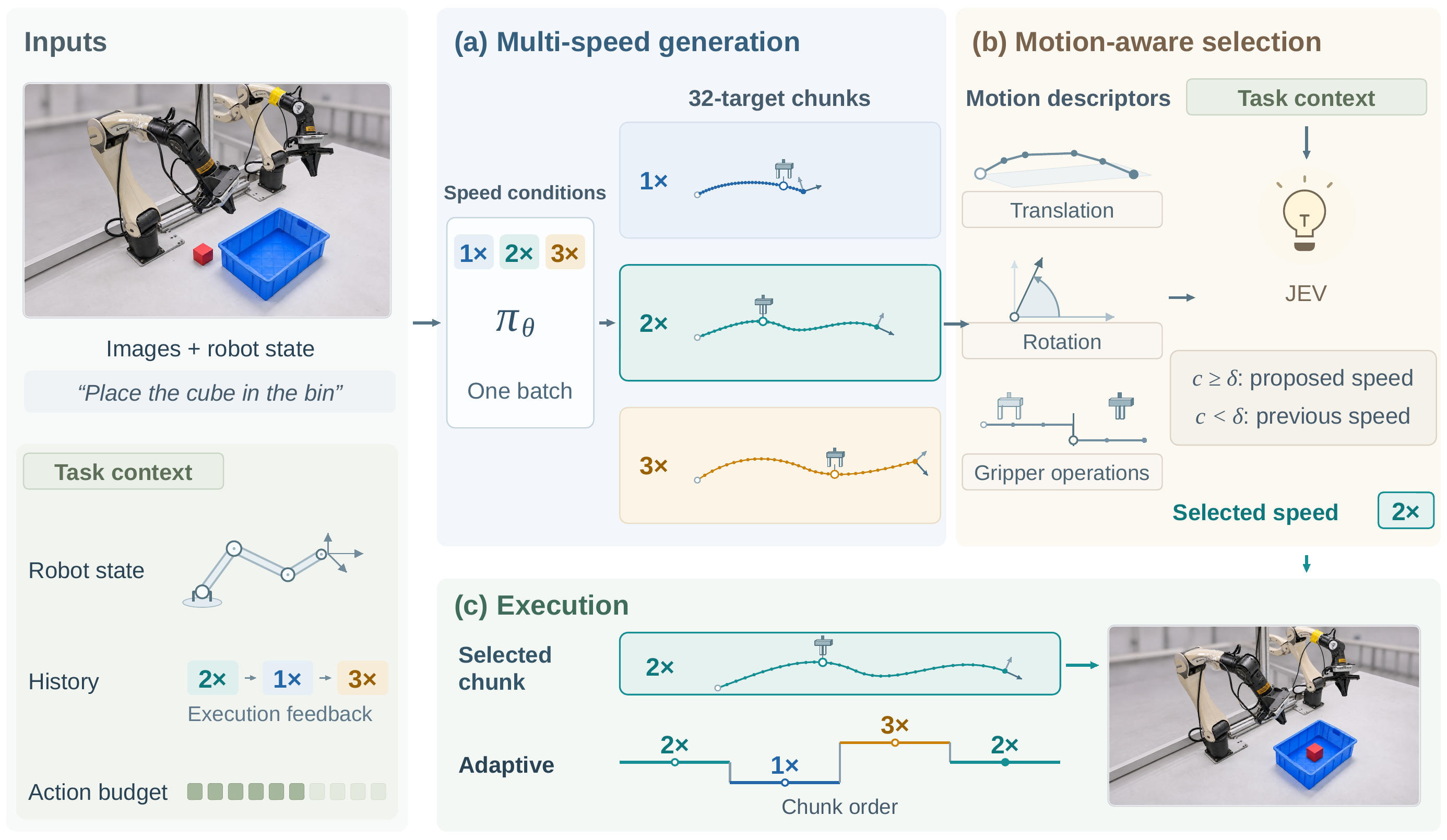}
    \caption{\textbf{Overview of SpeedWAM execution.}
    (a) One model generates action chunks for the real-robot speed set
    $\{1,2,3\}$ in one batch.
    (b) JEV evaluates motion descriptors using task context
    and proposes a speed condition with confidence $c$.
    If $c<\delta$, the previous speed is retained.
    (c) The robot executes the selected chunk; new observations,
    robot state, and execution history inform the next decision.}
    \label{fig:method}
    \vspace{-10pt}
\end{figure}}

\noindent\textbf{Multi-Speed Action Generation.}
Given the same observations $o_t$, robot state $p_t$,
and instruction $\ell$, we generate an action chunk
$\widehat A_t^{(s)}$ for each speed condition
$s\in\mathcal S$.
These chunks allow the selector to compare how the
motions proposed at different speeds would advance
the task and whether they could compromise task
success.
We generate all chunks in one inference batch
to reduce action-generation latency.

\noindent\textbf{Motion Evaluation and Speed Selection.}
We construct motion descriptors and provide them,
together with the current task state and execution
history, to TypeSafe's JEV model~\citep{typesafe2026}
for speed selection.
For each action chunk, we construct a motion descriptor
$\phi_t^{(s)}$ that describes the movements and gripper
operations proposed at that speed.
From the generated action targets and current robot
state, we compute quantities such as path length,
maximum translation and rotation between
successive targets, the final target pose, and
the timing of gripper opening and closing.
The selector uses these descriptors with
the current task state and execution history to
compare how the proposed motions would advance
the task.

We provide the selector with task context $\kappa_t$,
which includes the instruction, current task state,
recent execution history, and the remaining
action-target budget.
The current task state includes the robot state
and additional task-state information when available.
The history records previously selected speeds and
execution feedback, helping the selector decide
whether to maintain or adjust the speed.
The budget specifies how many more action targets
the episode limit allows.
We instruct JEV to prioritize task completion and,
among candidates judged similarly likely to succeed,
prefer the one expected to complete the task faster.

\Needspace{6\baselineskip}
Given the motion descriptors and task context,
JEV returns a proposed speed condition $\widetilde s_t$
and a confidence score $c_t$:
\begin{equation}
(\widetilde s_t,c_t)
=
J_{\rho(q)}
\left(
\kappa_t,
\left\{(s,\phi_t^{(s)})\right\}_{s\in\mathcal S}
\right),
\label{eq:jev-selection}
\end{equation}
where $\rho(q)$ specifies the evaluation prompt
and how the motion descriptors and task context
are constructed for task $q$.
Here, $c_t\in[0,1]$ is JEV's confidence in its choice
among the candidate speeds.

We adopt the proposed speed condition $\widetilde s_t$
when JEV's confidence score $c_t$ meets a threshold
$\delta$; otherwise, we retain the previous speed condition:
\begin{equation}
s_t=
\begin{cases}
\widetilde s_t, & c_t\geq\delta,\\
s_{t-1}, & c_t<\delta.
\end{cases}
\label{eq:hold}
\end{equation}
We set $\delta=0.15$ empirically and initialize $s_{-1}=1$.

\noindent\textbf{Execution and Context Update.}
The robot executes the action chunk
$\widehat A_t^{(s_t)}$ corresponding to the selected
speed $s_t$.
After execution, we use the new observations and
robot state to generate actions for the next decision.
We record the selected speed and execution feedback
in the execution history, so that the next speed
selection can account for what has already happened.

\section{Experiments}
\label{sec:experiments}

We evaluate SpeedWAM in simulation and on real robots,
focusing on task-completion time and success rate.
Comparisons between models at fixed speed conditions
assess their ability to shorten execution time while
maintaining task success.
We then compare the full adaptive system with
fixed-speed execution of the same trained SpeedWAM
model to assess how adaptive control balances
task success and completion time.
Runtime analysis examines time savings and online costs,
while ablations evaluate multi-speed learning, video
supervision, and the information used for speed selection.

\subsection{Experimental Setup}
\label{sec:experimental_setup}
\noindent\textbf{Benchmarks.}
We train SpeedWAM on 27,500 demonstrations covering
50 RoboTwin~\citep{chen2025robotwin} tasks, with
50 clean and 500 randomized demonstrations per task.
We evaluate all 50 tasks under the clean benchmark setting.
For baseline comparisons, we separately train all models,
including SpeedWAM, on the same ten-task subset.
Both evaluations use 100 episodes per task and setting.
On AgileX robots, all three models use the same
training demonstrations: 219 for bowl-to-box,
330 for spoon-to-plate, and 220 for fork-to-basket.
Each task is evaluated with 20 trials per setting.

\noindent\textbf{Compared Methods.}
We compare SpeedWAM with the vision--language--action
model $\pi_{0.5}$~\citep{black2025pi05} and
Fast-WAM~\citep{yuan2026fastwam}, another world--action model.
We train mixed-speed variants of all three models
with speed conditions as inputs.
Using the same trained mixed-speed SpeedWAM model,
we compare the full adaptive system with keeping
the speed condition fixed throughout the task.
Selector ablations examine the roles of candidate
motion information and task context.

\noindent\textbf{Evaluation Metrics.}
We report success rate (SR) and task-completion time.
Simulated execution time measures elapsed simulation
time during robot execution.
End-to-end time measures the total wall-clock
duration, including observation acquisition,
action generation, speed selection, and robot
execution.
Real-world completion time runs from rollout start to
operator-confirmed task completion, excluding return motion.
We compute per-task speedups relative to the same
mixed-speed model at $1\times$, then average completion
times and speedups equally across tasks.

\noindent\textbf{Implementation Details.}
For RoboTwin experiments, we train SpeedWAM using
AdamW with a peak learning rate of $10^{-4}$.
The global batch size is 896 for the 50-task model
and 64 for the ten-task models.
SpeedWAM generates actions using ten denoising steps
with BF16 precision.
We empirically select speed conditions
$\mathcal S=\{1,4,8,12\}$ for RoboTwin
and $\mathcal S=\{1,2,3\}$ for real robots.
For adaptive speed selection, we query \texttt{jev-1.13.0}
through its API between action chunks, using
structured text inputs.
On real robots, the selector obtains current
end-effector poses and gripper openings from
robot feedback.

\subsection{Main Results}
\label{sec:main-results}

\noindent\textbf{Simulation Results.}
Across 50 RoboTwin tasks, using a higher speed condition
throughout the task reduces simulated execution time
but can lower success rate (Table~\ref{tab:main}).
Setting the speed condition to $8\times$ yields an
average simulated execution speedup of $4.02\times$
relative to the $1\times$ condition, while SR decreases
only slightly, from 89.82\% to 88.86\%.
Increasing the speed condition to $12\times$ raises
the measured speedup to $5.01\times$, but SR drops
further to 86.34\%.

\begin{table}[!htb]
\centering
\iflatexml\else\begin{minipage}{\linewidth}\fi
\centering
\fontsize{10}{11.5}\selectfont
\setlength{\tabcolsep}{5pt}
\renewcommand{\arraystretch}{1.18}
\caption{\textbf{Execution acceleration on 50 RoboTwin tasks.}
All settings share one mixed-speed SpeedWAM model.
The first four settings use a constant speed condition;
adaptive control adjusts the speed condition during execution.
SR is success rate; $R^{\mathrm{sim}}$ and $R^{\mathrm{e2e}}$
are simulated execution and end-to-end speedups
relative to $1\times$.
Speedups are computed per task from mean completion times, then averaged equally across tasks.}
\label{tab:main}
\iflatexml
\def\speedwamtablebegin{\begin{tabularx}{\linewidth}{lrrrrr}}
\else
\def\speedwamtablebegin{\begin{tabularx}{\linewidth}{p{0.25\linewidth}*{4}{>{\raggedleft\arraybackslash}X}>{\columncolor[HTML]{F7F9FC}\raggedleft\arraybackslash}X}}
\fi
\speedwamtablebegin
\toprule
Execution setting & $1\times$ & $4\times$ & $8\times$ & $12\times$ & \textbf{Adaptive} \\
\midrule
SR (\%) $\uparrow$ & 89.82 & 89.68 & 88.86 & 86.34 & \textbf{92.72} \\
$R^{\mathrm{sim}}$ $\uparrow$ & 1.00 & 2.66 & 4.02 & \textbf{5.01} & 2.58 \\
$R^{\mathrm{e2e}}$ $\uparrow$ & 1.00 & 2.12 & 3.50 & \textbf{5.45} & 1.77 \\
\bottomrule
\end{tabularx}

\iflatexml\else\end{minipage}\fi
\end{table}

\begin{figure}[!htb]
\centering
\includegraphics[width=0.84\linewidth]{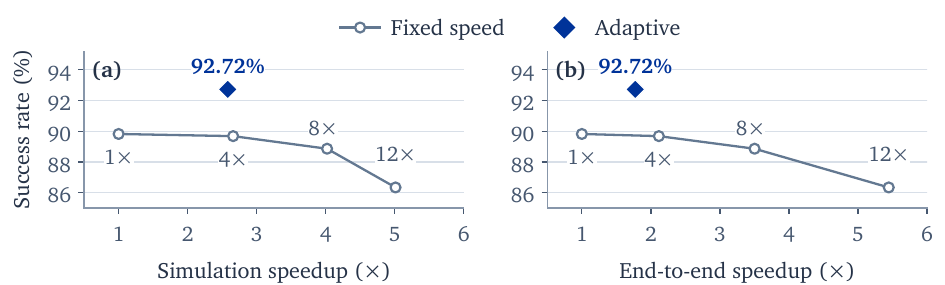}
    \caption{\textbf{Success--speed trade-offs on RoboTwin.}
    50 tasks, 100 episodes each.
    Speedups over the same SpeedWAM policy at $1\times$:
    (a) simulated execution; (b) end-to-end, with online computation.
    Labels show fixed speed conditions; lines are visual guides.}
    \label{fig:tradeoff}
\end{figure}

Our motion-aware adaptive speed control achieves
92.72\% SR, higher than all four fixed-speed settings
(Fig.~\ref{fig:tradeoff}).
Relative to the same model at $1\times$, it improves
SR by 2.90 percentage points and achieves an average
$1.77\times$ end-to-end speedup, including action
generation and speed \mbox{selection}.
From 10,000 resamples of the 50 tasks, the 95\%
task-bootstrap intervals are $[0.70,5.44]$ percentage
points for the SR gain and $[1.59,1.97]$ for average speedup.
Mean end-to-end time decreases on 46 of the 50 tasks
relative to $1\times$.

Adaptive control improves both average SR and
completion time relative to $1\times$, while
fixed higher-speed execution offers greater time
savings at lower average SR.
For example, compared with adaptive control,
the $8\times$ setting has a shorter mean end-to-end
completion time (10.81 s versus 24.28 s), but a
lower SR (88.86\% versus 92.72\%).

With all three models trained on the same ten-task
subset, SpeedWAM achieves shorter simulated execution
times than both speed-conditioned $\pi_{0.5}$ and
Fast-WAM at the $8\times$ and $12\times$ conditions
(Table~\ref{tab:baseline-ten}).
At $12\times$, it reduces simulated execution time
by 35.5\% compared with $\pi_{0.5}$ while improving
SR by 16.7 percentage points.
Compared with Fast-WAM at the same condition,
it reduces simulated execution time by 20.9\%,
with SRs of 83.0\% and 85.5\%, respectively.
At $12\times$, SpeedWAM executes faster than both models,
with higher success than $\pi_{0.5}$ and slightly lower
success than Fast-WAM.

\begin{table}[!htb]
\centering
\fontsize{10}{11.5}\selectfont
\setlength{\tabcolsep}{4pt}
\renewcommand{\arraystretch}{1.18}
\caption{\textbf{Model comparison on ten RoboTwin tasks.}
Training uses $1\times$ only or multiple speeds
with speed conditioning (Mixed).
SR is success rate. $T^{\mathrm{sim}}$ is simulated execution
time, averaged within each task,
then equally across tasks.
Bold indicates the best result across models
with the same training and speed setting.}
\label{tab:baseline-ten}

\iflatexml
\def\speedwamtablebegin{\begin{tabularx}{\linewidth}{lllrr}}
\else
\def\speedwamtablebegin{\begin{tabularx}{\linewidth}{p{0.24\linewidth}p{0.20\linewidth}p{0.16\linewidth}*{2}{>{\raggedleft\arraybackslash}X}}}
\fi
\speedwamtablebegin
\toprule
Model & Training & Setting
& SR (\%) $\uparrow$ & $T^{\mathrm{sim}}$ (s) $\downarrow$ \\
\midrule

\multirow{5}{*}{$\pi_{0.5}$}
& $1\times$-only & $1\times$ & 70.00 & \textbf{60.63} \\
\cmidrule(lr){2-5}
& \multirow{4}{*}{Mixed}
& $1\times$ & 69.20 & \textbf{61.12} \\
& & $4\times$ & 68.80 & 29.70 \\
& & $8\times$ & 69.70 & 21.08 \\
& & $12\times$ & 66.30 & 20.84 \\

\midrule
\multirow{5}{*}{Fast-WAM}
& $1\times$-only & $1\times$ & \textbf{88.70} & 60.97 \\
\cmidrule(lr){2-5}
& \multirow{4}{*}{Mixed}
& $1\times$ & \textbf{83.80} & 62.01 \\
& & $4\times$ & \textbf{86.80} & \textbf{27.96} \\
& & $8\times$ & \textbf{84.90} & 19.49 \\
& & $12\times$ & \textbf{85.50} & 16.99 \\

\midrule
\rowcolor[HTML]{F7F9FC}
\iflatexml\multirow{5}{*}{\textbf{SpeedWAM}}\fi
& $1\times$-only & $1\times$ & 82.90 & 75.70 \\
\cmidrule(lr){2-5}
\rowcolor[HTML]{F7F9FC}
& \iflatexml\multirow{4}{*}{Mixed}\fi & $1\times$ & 79.90 & 79.12 \\
\rowcolor[HTML]{F7F9FC}
& & $4\times$ & 82.30 & 29.68 \\
\rowcolor[HTML]{F7F9FC}
& & $8\times$ & 84.00 & \textbf{18.08} \\
\rowcolor[HTML]{F7F9FC}
\iflatexml\else\multirow{-5}{*}{\textbf{SpeedWAM}}\fi
& \iflatexml\else\multirow{-4}{*}{Mixed}\fi
& $12\times$ & 83.00 & \textbf{13.44} \\

\bottomrule
\end{tabularx}
\end{table}

\begin{figure}[!htb]
    \centering
    \includegraphics[width=\textwidth]{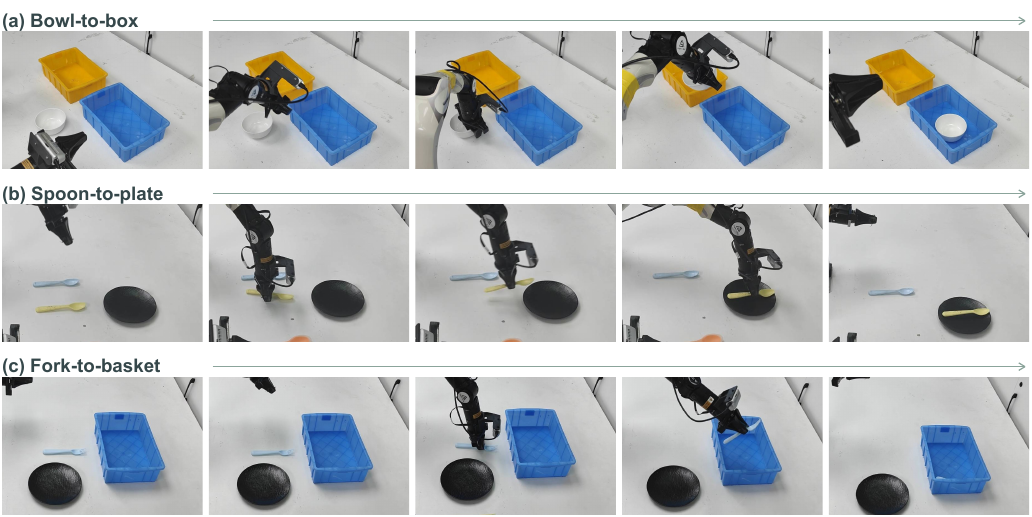}
    \caption{\textbf{Real-world executions with adaptive speed control.}
    Selected frames from bowl-to-box, spoon-to-plate, and
    fork-to-basket rollouts, shown from top to bottom.}
    \label{fig:realworld-execution-gallery}
\end{figure}

\Needspace{3\baselineskip}
\noindent\textbf{Real-World Results.}
Figure~\ref{fig:realworld-execution-gallery} illustrates
adaptive execution on the three real-world tasks.
On real robots, SpeedWAM achieves shorter completion
times but lower average SR when using higher speed
conditions throughout the task
(Table~\ref{tab:real}).

\begin{table}[!htb]
\centering
\fontsize{9}{11.2}\selectfont
\setlength{\tabcolsep}{2.5pt}
\renewcommand{\arraystretch}{1.16}
\caption{\textbf{Execution acceleration on AgileX robots.}
Models are trained separately per task, with 20 trials per setting.
All models use mixed-speed training.
SR is success rate. $T^{\mathrm{real}}$ is the mean time from rollout
start to operator-confirmed completion,
excluding return motion. Averages weight the three tasks equally. Bold marks the best averages across mixed-speed models
at each fixed speed condition.}
\label{tab:real}
\label{tab:real-time}
\iflatexml
\def\speedwamtablebegin{\begin{tabularx}{\linewidth}{llrrrrrrrr}}
\else
\def\speedwamtablebegin{\begin{tabularx}{\linewidth}{lc*{8}{>{\raggedleft\arraybackslash}X}}}
\fi
\speedwamtablebegin
\toprule
& & \multicolumn{2}{c}{Bowl-to-box} & \multicolumn{2}{c}{Spoon-to-plate}
& \multicolumn{2}{c}{Fork-to-basket} & \multicolumn{2}{c}{\textbf{Average}} \\
\cmidrule(lr){3-4}\cmidrule(lr){5-6}\cmidrule(lr){7-8}\cmidrule(lr){9-10}
Model & Setting
& \shortstack{SR $\uparrow$\\(\%)} & \shortstack{$T^{\mathrm{real}}\downarrow$\\(s)}
& \shortstack{SR $\uparrow$\\(\%)} & \shortstack{$T^{\mathrm{real}}\downarrow$\\(s)}
& \shortstack{SR $\uparrow$\\(\%)} & \shortstack{$T^{\mathrm{real}}\downarrow$\\(s)}
& \shortstack{SR $\uparrow$\\(\%)} & \shortstack{$T^{\mathrm{real}}\downarrow$\\(s)} \\
\midrule
\multirow{3}{*}{$\pi_{0.5}$}
& $1\times$ & 85.00 & 14.01 & 95.00 & 15.78
& 90.00 & 17.02 & 90.00 & \textbf{15.60} \\

& $2\times$ & 75.00 & 7.15 & 75.00 & 8.19
& 80.00 & 9.87 & 76.67 & \textbf{8.40} \\

& $3\times$ & 55.00 & 5.09 & 40.00 & 6.43
& 45.00 & 7.36 & 46.67 & \textbf{6.29} \\
\midrule
\multirow{3}{*}{Fast-WAM} & $1\times$ & 90.00 & 23.20 & 80.00 & 25.77 & 75.00 & 34.95 & 81.67 & 27.97 \\ %
 & $2\times$ & 75.00 & 17.99 & 60.00 & 20.14 & 60.00 & 22.86 & 65.00 & 20.33 \\ %
 & $3\times$ & 45.00 & 12.10 & 40.00 & 12.84 & 45.00 & 15.91 & 43.33 & 13.62 \\ %
\midrule
\multirow{4}{*}{\textbf{SpeedWAM}}
& $1\times$ & 100.00 & 19.91 & 95.00 & 22.05
& 100.00 & 31.15 & \textbf{98.33} & 24.37 \\

& $2\times$ & 100.00 & 12.61 & 85.00 & 12.33
& 75.00 & 19.60 & \textbf{86.67} & 14.85 \\

& $3\times$ & 75.00 & 8.96 & 75.00 & 8.83
& 70.00 & 11.97 & \textbf{73.33} & 9.92 \\
\rowcolor[HTML]{F7F9FC}
 & \textbf{Adaptive} & 95.00 & 12.03 & 90.00 & 13.65 & 100.00 & 17.95 & 95.00 & 14.54 \\ %
\bottomrule
\end{tabularx}
\end{table}

\Needspace{2\baselineskip}
Using the $2\times$ and $3\times$ speed conditions
throughout the task achieves average speedups of
$1.65\times$ and $2.44\times$, respectively, relative
to the same model at $1\times$.
However, average SR decreases from 98.33\% at $1\times$
to 86.67\% at $2\times$ and 73.33\% at $3\times$.

Compared with using the $2\times$ condition throughout
the task, our motion-aware adaptive speed control
improves average SR from 86.67\% to 95.00\% at a
similar average completion time
(14.85 s versus 14.54 s).
The benefit is particularly clear on fork-to-basket,
where adaptive control raises SR from 75\% to 100\%
and reduces completion time from 19.60 s to 17.95 s
compared with using the $2\times$ condition throughout
the task.
Relative to the same model at $1\times$, it achieves
an average $1.67\times$ speedup, while average SR
decreases from 98.33\% to 95.00\%.

\Needspace{3\baselineskip}
Compared with speed-conditioned $\pi_{0.5}$ and
Fast-WAM, SpeedWAM achieves higher average SR
at all three speed conditions, with a larger
advantage at higher speed conditions
(Table~\ref{tab:real}).
At $3\times$, it achieves 73.33\% average SR,
compared with 46.67\% for $\pi_{0.5}$ and 43.33\%
for Fast-WAM.

\Needspace{3\baselineskip}
SpeedWAM also achieves shorter average completion
times than Fast-WAM at all three speed conditions.
With motion-aware adaptive speed control, SpeedWAM
averages 95.00\% SR and 14.54 s completion time,
outperforming $\pi_{0.5}$ at $1\times$
(90.00\% and 15.60 s).

\begin{figure}[!htb]
    \centering
    \includegraphics[
        width=0.86\linewidth
    ]{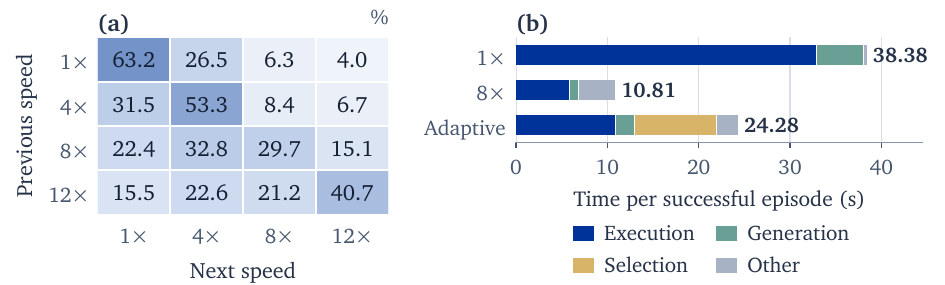}
    \caption{\textbf{Adaptive execution on RoboTwin.}
    (a) Row-normalized transitions among applied speed
    conditions (\%) over all 5,000 episodes, excluding
    initial selections.
    (b) Wall-clock time averaged over successful episodes
    per task and equally across 50 tasks.
    Generation: all action-generation calls;
    Other: observation acquisition, candidate submission,
    and residual overhead. Bar labels: totals.}
    \label{fig:adaptive-execution}
\end{figure}

\noindent\textbf{Analysis of Adaptive Execution.}
On RoboTwin, adaptive control changes the speed
condition at least once in 66.6\% of successful
episodes with multiple action chunks.
We observe increases and decreases in the speed
condition (Fig.~\ref{fig:adaptive-execution}(a)).

Compared with execution at $1\times$, adaptive speed
control reduces end-to-end completion time after
accounting for action generation and speed selection
(Fig.~\ref{fig:adaptive-execution}(b)).
It reduces the average number of action chunks needed
for successful completion from 6.80 to 2.36.
Although each decision generates candidates at all
four speeds, fewer action-generation calls reduce
the mean total generation time per episode from
5.20~s to 2.01~s.
Mean robot execution time also decreases from
32.87 s to 10.92 s.
Together, these savings outweigh the average total
speed-selection time of 9.00 s per successful
RoboTwin episode, including local processing
and \mbox{API waiting}.
Including all online costs, mean end-to-end
completion time decreases from 38.38 s to 24.28 s.

\begin{figure}[!htb]
    \centering
    \includegraphics[width=\textwidth]{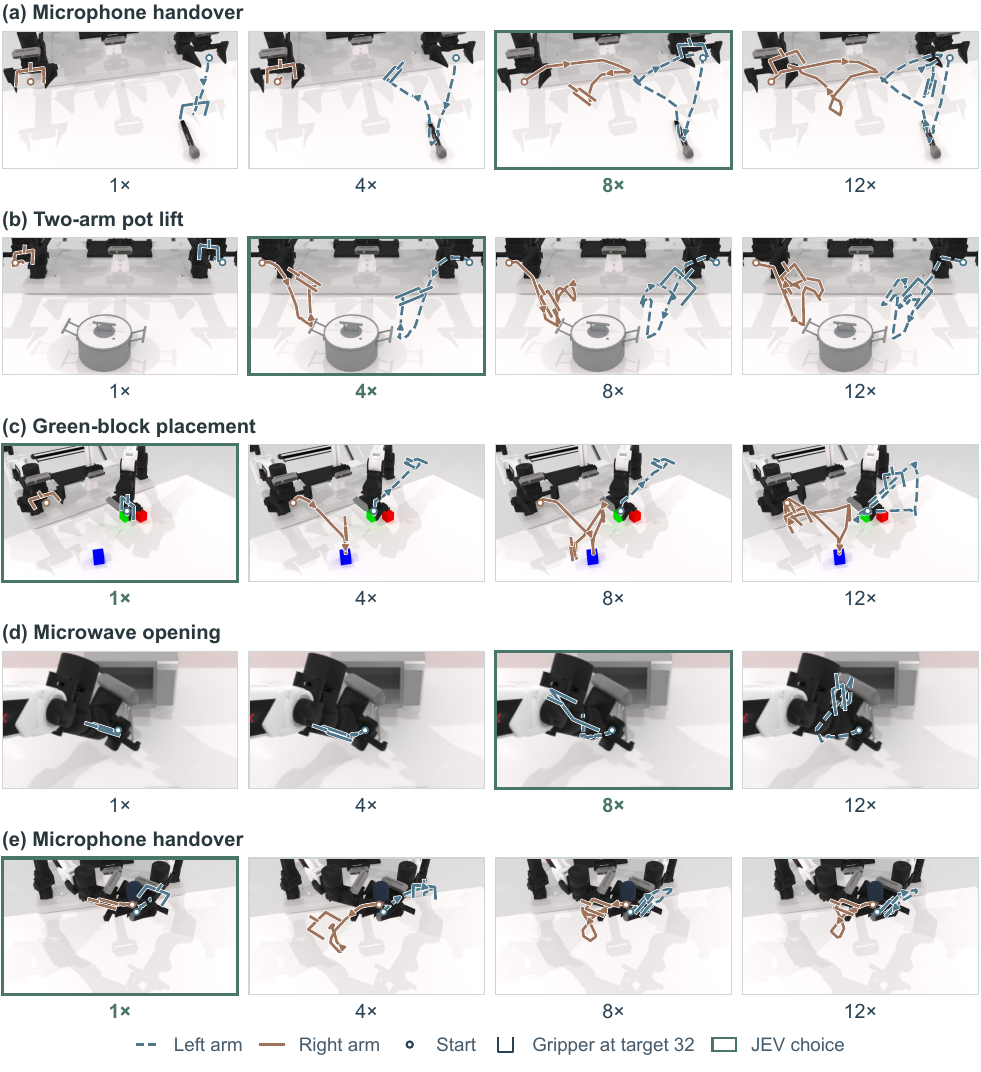}
    \caption{\textbf{Motion-aware speed selection on RoboTwin.}
    Each row compares all four 32-target chunks from the same
    observation at different speed conditions; green marks
    JEV's recorded choice. Curves show proposed gripper-center
    paths; symbols show final gripper poses and relative openings.}
    \label{fig:motion-candidates}
\end{figure}

\Needspace{3\baselineskip}
Figure~\ref{fig:motion-candidates} compares all four speed-conditioned
action chunks and recorded speed choices for five decisions.
Each candidate contains 32 action targets.
In the microphone-handover example in row~(a),
the $1\times$ candidate only approaches the microphone,
whereas the selected $8\times$ candidate also includes
motions for grasping and handover.
In the pot-lifting example in row~(b), the selector chooses
the $4\times$ candidate over the $12\times$ candidate.
In rows~(a) and~(b), the selected motions complete
the task within a single action chunk.
Row~(c) shows a $1\times$ choice during green-block placement.
Row~(d) shows an $8\times$ choice for microwave opening, between
the local $1\times$ and $4\times$ motions and the larger
$12\times$ excursion.
Row~(e) shows a $1\times$ candidate with the receiving gripper
kept closed, while faster candidates include longer paths
and additional gripper transitions.

\begingroup
\widowpenalty=10000
\clubpenalty=10000
\subsection{Ablation Studies}
\label{sec:ablation-studies}

We examine the contributions of multi-speed learning
and motion-aware adaptive speed control.
We evaluate multi-speed learning on the ten-task
RoboTwin subset and adaptive speed control on
all 50 tasks.

\noindent\textbf{Mixed-Speed Training.}
We compare one mixed-speed model with four single-speed
models, using comparable training budgets per model
(Table~\ref{tab:training}).
The mixed-speed model samples the four speed conditions
with equal probability, so about one quarter of its
training samples correspond to each speed, whereas
each single-speed model trains entirely at one speed.
Despite fewer training samples at each speed,
the mixed-speed model differs from the single-speed
models by at most 3.70 percentage points in SR
and 3.42 s in mean simulated execution time.
These results show that one model can support all four
speed conditions, achieving higher SR and shorter
simulated execution times than the corresponding
single-speed models at $8\times$ and $12\times$.

\begin{table}[!htb]
\centering
\fontsize{10}{11.5}\selectfont
\setlength{\tabcolsep}{4pt}
\renewcommand{\arraystretch}{1.18}
\caption{\textbf{Ablations of multi-speed learning.}
Ten RoboTwin tasks, 100 episodes per task and setting,
and comparable training budgets per model.
The single-speed results come from four separately
trained models, one per speed condition.
All other variants use mixed-speed training.
Simulated execution time $T^{\mathrm{sim}}$ is averaged
within each task and equally
across tasks.}
\label{tab:training}
\label{tab:video-training}
\label{tab:mixed-speed-training}
\iflatexml
\def\speedwamtablebegin{\begin{tabularx}{\linewidth}{lrrrrrr}}
\else
\def\speedwamtablebegin{\begin{tabularx}{\linewidth}{p{0.12\linewidth}*{6}{>{\raggedleft\arraybackslash}X}}}
\fi
\speedwamtablebegin
\toprule
 & \multicolumn{2}{c}{\shortstack{Single-speed\\models}}
 & \multicolumn{2}{c}{\shortstack{w/o video\\supervision}}
 & \multicolumn{2}{c}{\cellcolor[HTML]{F7F9FC}\textbf{SpeedWAM}} \\
\cmidrule(lr){2-3}\cmidrule(lr){4-5}\cmidrule(lr){6-7}
Setting
 & \shortstack{SR $\uparrow$\\(\%)} & \shortstack{$T^{\mathrm{sim}}\downarrow$\\(s)}
 & \shortstack{SR $\uparrow$\\(\%)} & \shortstack{$T^{\mathrm{sim}}\downarrow$\\(s)}
 & \cellcolor[HTML]{F7F9FC}\shortstack{SR $\uparrow$\\(\%)}
 & \cellcolor[HTML]{F7F9FC}\shortstack{$T^{\mathrm{sim}}\downarrow$\\(s)} \\
\midrule
$1\times$ & \textbf{82.90} & \textbf{75.70}
& 75.20 & 83.95
& \cellcolor[HTML]{F7F9FC}79.90
& \cellcolor[HTML]{F7F9FC}79.12 \\

$4\times$ & 81.80 & \textbf{26.58}
& 79.50 & 32.16
& \cellcolor[HTML]{F7F9FC}\textbf{82.30}
& \cellcolor[HTML]{F7F9FC}29.68 \\

$8\times$ & 80.30 & 18.49
& 77.00 & 18.55
& \cellcolor[HTML]{F7F9FC}\textbf{84.00}
& \cellcolor[HTML]{F7F9FC}\textbf{18.08} \\

$12\times$ & 80.40 & 14.24
& 74.00 & 14.18
& \cellcolor[HTML]{F7F9FC}\textbf{83.00}
& \cellcolor[HTML]{F7F9FC}\textbf{13.44} \\
\midrule
\multicolumn{3}{l}{w/o speed conditioning}
& \multicolumn{2}{r}{SR $\uparrow$: 76.70\%}
& \multicolumn{2}{r}{$T^{\mathrm{sim}}\downarrow$: 25.23 s} \\
\bottomrule
\end{tabularx}
\end{table}

\Needspace{3\baselineskip}
\noindent\textbf{Speed Conditioning.}
To assess speed conditioning, we train on the same
demonstrations at all four speeds but omit the speed input.
Without the speed condition, the model achieves
76.70\% SR and a mean simulated execution time
of 25.23 s (Table~\ref{tab:training}).
Its SR is lower than the full model's at all four
speed conditions, while its execution time lies
between the $4\times$ and $8\times$ results.
Speed conditioning enables speed selection and improves
task success over mixed-speed training alone.

\Needspace{4\baselineskip}
\noindent\textbf{Video Supervision.}
To assess whether video supervision improves action
generation at different speeds, we train the model
without the video loss while keeping action supervision
and speed conditioning unchanged.
Video supervision improves SR at all four speed
conditions, with an average gain of 5.88 percentage
points (Table~\ref{tab:training}).
The gains are largest at $8\times$ and $12\times$,
reaching 7.0 and 9.0 percentage points, respectively.
These results show that video supervision helps the
model learn actions that succeed at higher speeds,
although it generates only actions at deployment.

\Needspace{4\baselineskip}
\noindent\textbf{Motion-Aware Adaptive Speed Control.}
To assess the contribution of candidate motion
information, we remove motion descriptors
while retaining the same multi-speed policy,
four-candidate generation, and JEV model
(Table~\ref{tab:jev-ablation}).
The selector still receives the current task state
and execution history.
Without motion descriptors, mean end-to-end completion
time increases from 24.28 s to 36.75 s, while SR
decreases from 92.72\% to 91.50\%.
This suggests that evaluating the proposed
motions helps the selector choose speeds that shorten
task-completion time.

\begin{table}[!htb]
\centering
\fontsize{10}{11.5}\selectfont
\setlength{\tabcolsep}{4pt}
\renewcommand{\arraystretch}{1.18}
\caption{\textbf{Ablations of motion-aware adaptive speed control.}
All variants use the same mixed-speed SpeedWAM model
and generate candidates at all four speed conditions
on 50 RoboTwin tasks (100 episodes per task and variant).
$R^{\mathrm{sim}}$ and $R^{\mathrm{e2e}}$ denote simulated
execution and end-to-end speedups relative to this
model at $1\times$.
Speedups are computed per task from mean completion
times, then averaged equally across tasks.}
\label{tab:jev-ablation}
\iflatexml
\def\speedwamtablebegin{\begin{tabularx}{\linewidth}{lrrr}}
\else
\def\speedwamtablebegin{\begin{tabularx}{\linewidth}{p{0.40\linewidth}*{3}{>{\raggedleft\arraybackslash}X}}}
\fi
\speedwamtablebegin
\toprule
\multirow{2}{*}{Variant} & \multirow{2}{*}{SR (\%) $\uparrow$}
 & \multicolumn{2}{c}{Speedup $\uparrow$} \\
\cmidrule(lr){3-4}
 & & $R^{\mathrm{sim}}$ & $R^{\mathrm{e2e}}$ \\
\midrule
w/o motion descriptors & 91.50 & 1.76 & 1.22 \\ %
w/o task-state information & 90.38 & 1.72 & 1.11 \\ %
w/o execution history & 90.12 & 2.41 & 1.67 \\ %
w/o confidence hold & 90.06 & \textbf{2.70} & \textbf{1.91} \\ %
\midrule
\rowcolor[HTML]{F7F9FC}
\textbf{Adaptive} & \textbf{92.72} & 2.58 & 1.77 \\ %
\bottomrule
\end{tabularx}
\end{table}

\Needspace{3\baselineskip}
We also evaluate a select-first variant using
the same policy and JEV model to choose a speed
from task context before generating one action chunk.
Despite generating four candidates per decision,
the full method reduces mean end-to-end completion
time from 31.06~s to 24.28~s.

\Needspace{3\baselineskip}
\begingroup\looseness=-1
Across all 50 RoboTwin tasks, we remove the additional
task-state information and descriptors derived from it,
including those in the execution history.
The selector retains descriptions of the proposed
movements and gripper operations, current robot state,
and a history of speed choices and robot feedback.
This variant achieves 90.38\% SR and a $1.11\times$
end-to-end speedup.
The full method achieves higher SR and greater
end-to-end speedup.
\par\endgroup

To assess whether past execution helps speed selection,
we remove execution history while retaining the
current task state and motion descriptors.
Removing execution history reduces SR from 92.72\%
to 90.12\% and end-to-end speedup from $1.77\times$
to $1.67\times$.
These results suggest that execution history provides
useful information for speed selection beyond the
current state and candidate motions.

We test applying the proposed speed regardless of confidence.
This increases end-to-end speedup from $1.77\times$
to $1.91\times$, but reduces SR from 92.72\%
to 90.06\%.
Retaining the previous speed at low confidence
improves task success at the cost of a lower
end-to-end speedup.
\par\endgroup
\FloatBarrier

\section{Conclusion and Limitations}
\label{sec:conclusion}

We presented SpeedWAM, a framework for faster task
completion with high success rates through
motion-aware adaptive speed control. We train a single world--action model on action and
video demonstrations at different speeds, enabling
it to execute tasks at different speeds. By evaluating proposed motions using the current
task state and execution history, SpeedWAM adjusts
execution speed as the task progresses. 
On RoboTwin and real robots, adaptive speed control
shortens task-completion time relative to unaccelerated
execution of the same model and achieves higher
average SR than using any tested higher speed
condition throughout the task.

Our implementation generates candidates and selects
a speed between action chunks, so generation and
selection latency delay the start of the next chunk. Future work will explore when reassessment is needed and how to evaluate candidates more efficiently to reduce task-completion time.

\clearpage
\setcitestyle{numbers}
\renewcommand{\natexlab}[1]{#1}
\bibliographystyle{plainnat}
\iflatexml
\setcitestyle{numbers,square}
\makeatletter
\def\NAT@wrout#1#2#3#4#5{\NAT@@wrout{#1}{#2}{#3}{#4}{[#1]}{#5}}
\makeatother
\IfFileExists{main.bbl}{
}{\bibliography{main}}
\else
\bibliography{main}
\fi
\end{document}